\documentclass{article}
\PassOptionsToPackage{table}{xcolor}
\usepackage[main,preprint]{mystyle}
\usepackage[T1]{fontenc}
\usepackage{bxcoloremoji}
\usepackage{amsmath,amssymb,booktabs,tabularx,float}
\usetikzlibrary{arrows.meta,calc}
\hypersetup{pdftitle={A Deep Dive into Privileged Critics for Agentic RL}}
\title{A Deep Dive into Privileged Critics for Agentic RL}
\usepackage{etoolbox}
\makeatletter
\patchcmd{\@maketitle}{\rule{\z@}{24\p@}\@author}{\rule{\z@}{10\p@}\@author}{}{}
\makeatother
\author{
\textbf{Xintong Zhang}\textsuperscript{1,2},
\textbf{Yingqi Peng}\textsuperscript{1},
\textbf{Zicheng Liu}\textsuperscript{1},
\textbf{Wenhui Chen}\textsuperscript{1},
\textbf{Shuyi Ouyang}\textsuperscript{1},\\[3pt]
\textbf{Zijian Zou}\textsuperscript{1},
\textbf{Guannan Zhang}\textsuperscript{1},
\textbf{Yuwei Wu}\textsuperscript{2},
\textbf{Zhi Gao}\textsuperscript{2,\textdagger},
\textbf{Hongwei Xue}\textsuperscript{1,\textdagger}\\[4pt]
\normalfont
\textsuperscript{1}Accio Team, Alibaba Group\\
\textsuperscript{2}Beijing Key Laboratory of Intelligent Information Technology,\\
School of Computer Science \& Technology, Beijing Institute of Technology\\
}
\headerlogos{\includegraphics[height=0.5cm]{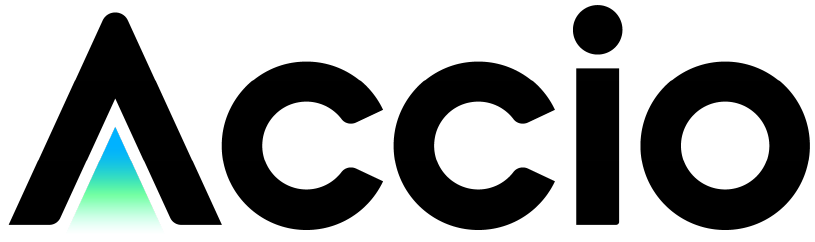}}

\newcommand{\github}{\raisebox{-1.5pt}{\includegraphics[height=1.05em]{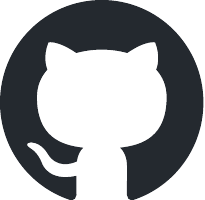}}}
\begin{document}
\vspace*{-44pt}
\maketitle
\insert\footins{\raggedright\noindent\footnotesize $^\dagger$Corresponding authors.\\This work was done during Xintong Zhang's internship at the Accio Team, Alibaba~Group.}
\thispagestyle{fancy}
\enlargethispage{8pt}
\vspace{-0.9cm}
\begingroup
\renewcommand{\baselinestretch}{0.95}
\begin{abstract}
Large language model (LLM) agents need accurate value estimates for
effective and sample-efficient reinforcement learning (RL) on long-horizon
tasks. Proximal Policy Optimization (PPO) relies on a critic to estimate
expected returns and guide policy updates. With only a terminal reward, the
critic must assess progress across interdependent decisions, yet
interaction histories alone may not reveal how tasks are evaluated. Many
training environments encode evaluation criteria in grading rubrics,
functional tests, and verification scripts used to compute terminal
rewards. Reference answers can improve policy learning when used as
privileged critic inputs, but the benefits of evaluation criteria are less
clear. We systematically investigate whether giving critics these criteria
improves policy performance and sample efficiency. Across Work General,
Code, and Terminal, Privileged PPO simply adds each task's existing
evaluation criteria to the critic's input. The actor sees only its
interaction history, and no additional annotations, rollouts, or inference
costs are required. Privileged PPO outperforms Standard PPO by 0.76--3.37
points across five benchmarks and reaches the same training reward targets
with 10.4\%--18.7\% fewer rollouts. The privileged critic more accurately
ranks trajectories from the same task by final reward. Controlled replay
shows that shifts in each trajectory's mean advantage explain most of the
change in raw advantages. Zero-reward trajectories also account for a
larger share of the batch gradient projection. These findings suggest that
privileged critics may improve policy learning by placing greater relative
weight on negative feedback from failed attempts, discouraging ineffective
behaviors. Our results highlight the potential of existing evaluation
criteria as a readily available source of privileged information for
long-horizon agent RL.
\par\vspace{0.3cm}
\noindent\coloremojicode{1F310}  \textbf{Project Page:} \href{https://Accio-Lab.github.io/PrivilegedPPO}{https://Accio-Lab.github.io/PrivilegedPPO} \vspace{0.1cm}

\github{}  \textbf{GitHub Repo:} \href{https://github.com/Accio-Lab/PrivilegedPPO}{https://github.com/Accio-Lab/PrivilegedPPO}
\end{abstract}
\endgroup
\vspace{-10pt}

\begingroup
\setlength{\intextsep}{0pt}
\captionsetup{font=small,skip=1pt,justification=justified,singlelinecheck=false}
\begin{figure}[H]
\centering
\includegraphics[width=1.0\linewidth]{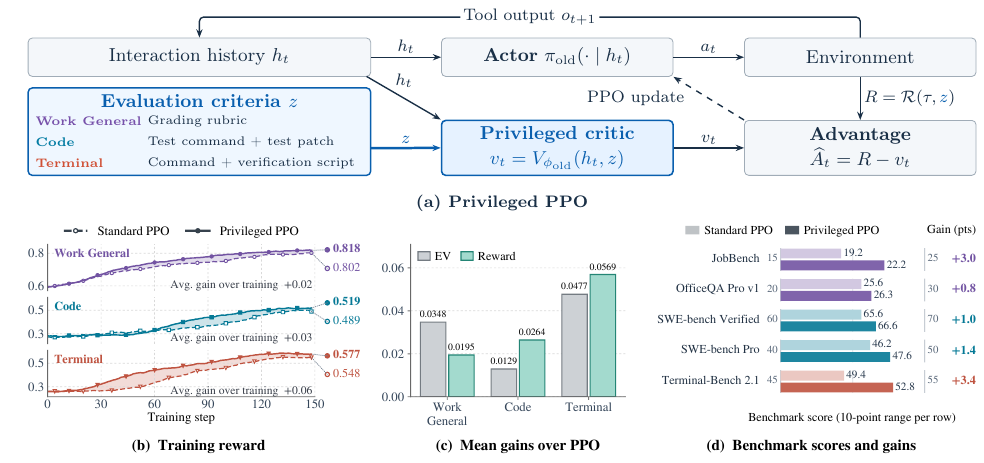}
\caption{\textbf{Privileged PPO for long-horizon agents.}
(a) Overview of Privileged PPO. Only the critic receives the evaluation criteria.
(b) Training reward by domain.
(c) Mean gains in critic EV and training reward over Standard PPO.
(d) Scores on five benchmarks.}
\label{fig:teaser}
\end{figure}
\endgroup

\section{Introduction}
\makeatletter
\renewcommand{\@textbottom}{\vskip 0pt plus 7pt}
\makeatother
\begingroup\linespread{1.035}\selectfont
\setlength{\parskip}{5.5pt plus 2pt}
Large language model (LLM) agents gather information, act, and revise
their plans over many turns \citep{pan2024training,ivison2026tmax,zhang2026adavdr,chen2026occamy}.
In reinforcement learning (RL), a single terminal reward may supervise
all these decisions. Group Relative Policy Optimization (GRPO) estimates
advantages by comparing rewards across attempts at the same task
\citep{shao2024deepseekmath}. Each attempt can require many costly tool
calls \citep{hou2026single,yan2026act}. Proximal Policy Optimization (PPO) can learn
from one attempt per task using a critic to predict the expected terminal
reward at each step \citep{schulman2017proximal,schulman2015high}.
For terminal agents, \citet{wei2026critic} found that PPO outperformed
GRPO at smaller batch sizes but performed similarly at the largest
batch size tested. In PPO, the critic's predictions directly shape the feedback
the actor receives.

In long-horizon tasks, three sources of uncertainty complicate value
estimation. (i) The prompt may leave the scoring criteria and their
weights implicit. (ii) Without intermediate rewards, the critic must infer
from tool outputs across turns whether local successes add up to meaningful
progress. (iii) Later tool calls may compound an early error or reveal
it in time for the agent to correct it.
In a financial reconciliation task, for example, an agent identified a
duplicate payment but overstated its amount. To predict the final score,
the critic must judge how much credit the finding earns, trace the error
through the balance calculation, and anticipate whether the agent will
correct it before submitting the report.

Prior work improves value estimation through critic pretraining
\citep{yue2025vapo} or scored attempts at the same task \citep{manvi2026token}.
The benefits of privileged inputs vary across tasks. In BPCO, reference
answers improved explained variance (EV) and AIME 2025 accuracy, whereas
grading rubrics improved EV without increasing reward on
OpenRubrics~\citep{qi2026best,liu2026openrubrics}.
Le Critique reported the largest gain from privileged inputs in multi-turn
Sudoku, where the critic saw the solved grid. The authors discussed grading
rubrics but did not test them as critic inputs \citep{venkatraman2026critique}.
\citet{wei2026critic} used grading tests and target states for terminal
agents but did not isolate their contribution in that setting.
\emph{Can task evaluation criteria help critics estimate returns more
accurately and improve policy performance and sample efficiency in
long-horizon agent tasks, where sparse and delayed rewards
make it difficult for critics to estimate returns from
interaction histories alone?}

To investigate this question, we systematically analyze the use of
task evaluation criteria as privileged information for the critic.
These criteria are the grading rubric in Work General, the test command
and test patch in Code, and the test command and verification script in
Terminal. Standard PPO and \textbf{Privileged PPO} use the same criteria
to compute terminal rewards (Figure~\ref{fig:teaser}a). Only the privileged
critic also uses them alongside the interaction history to estimate returns.
Each token's raw advantage equals the terminal reward minus the value
predicted just before that token. Even with the reward fixed, these
criteria can thus change the actor's feedback throughout a trajectory. The actor sees only its interaction history during training and
deployment. Privileged PPO requires no additional annotations or rollouts
and leaves actor inference unchanged.

Under matched rollout budgets, Privileged PPO improves mean training
reward and held-out performance (Figure~\ref{fig:teaser}b--d) and reaches
the same training reward targets sooner (Figure~\ref{fig:efficiency}).
To understand how the critic changes the actor's learning signals,
we replay the same trajectories with a fixed actor. Switching to the
privileged critic gives greater relative weight to negative feedback
from zero-reward attempts, which may discourage ineffective behaviors.

\Needspace{4\baselineskip}
Our contributions are threefold.
\begin{enumerate}
\setlength{\itemsep}{2pt}
\interlinepenalty=10000 \setlength{\parskip}{0pt}
\item We systematically analyze how grading rubrics, functional tests, and
verification scripts affect long-horizon agent RL when used as privileged
critic inputs. Controlled PPO comparisons isolate their contribution
to value estimation, policy performance, and sample efficiency.
\item Our experiments show that privileged critics achieve higher EV and
rank attempts at the same task more accurately in all three domains.
Privileged PPO gains
0.76--3.37 points on five held-out benchmarks and reaches the same
training reward targets with 10.4\%--18.7\% fewer rollouts.
\item Our theoretical analysis shows when evaluation criteria help predict
returns beyond what the history representation captures and how shifts
in each trajectory's mean advantage affect the policy gradient. In controlled
replay, these shifts explain 76.2\%--83.5\% of the mean squared change in raw advantages.
Zero-reward attempts contribute a larger share of the batch gradient projection.
\end{enumerate}

\Needspace*{8\baselineskip}
\linespread{1.05}\selectfont
\section{Related Work}
\label{sec:related}
\subsection{Reinforcement Learning for LLM Agents}
Long-horizon agent training involves a trade-off between the cost of
training a critic and that of sampling multiple trajectories per task.
Group Relative Policy Optimization (GRPO) avoids training a critic by
comparing rewards within a group of
rollouts for the same prompt \citep{shao2024deepseekmath}. In asynchronous
training, a single slow rollout can delay the entire group
\citep{hou2026single}. PPO incurs the additional cost of training a
critic, but can estimate token-level advantages from one rollout per
prompt \citep{schulman2017proximal,schulman2015high}. In multi-turn tasks,
\citet{li2026turn} find PPO more robust than GRPO, and
\citet{wei2026critic} show that GRPO generally needs larger batches to
match PPO as task horizons grow. Single-Rollout Asynchronous Optimization
(SAO) pairs a learned critic with one rollout per prompt to avoid waiting
for other trajectories, outperforming GRPO on coding and reasoning
benchmarks \citep{hou2026single}. In this single-rollout setting, PPO
relies heavily on the critic to provide accurate advantage estimates
for policy optimization. Improving value estimation is therefore
particularly important for long-horizon agents, where rewards are
often sparse and delayed.

\Needspace*{8\baselineskip}
\subsection{Critic Learning in LLM Reinforcement Learning}
Recent work on critic learning addresses both the accuracy of value
estimates and the effect of estimation errors on policy updates.
VAPO pretrains the critic to reduce initialization bias \citep{yue2025vapo},
while Best Practice Critic Optimization (BPCO) fits Monte Carlo returns
with predictions bounded to the reward range \citep{qi2026best}.
Other studies revisit how critics produce and learn value estimates.
GenAC generates a reasoning trace before predicting a value
\citep{shan2026bringing}. \citet{li2026rethinking} find that critic
predictions can remain nearly flat even when Monte Carlo estimates
change sharply across states. Their method, SP$^3$O, mitigates this
\emph{value flattening} by supervising only a few well-separated states
per response. To limit the impact of critic errors, Segmental Advantage
Estimation restricts bootstrapping to segment boundaries
\citep{gong2026segmental}, while EVPO uses batch-level explained variance
(EV) to switch between the critic and a batch-mean baseline
\citep{pan2026evpo}. These studies primarily focus on how the critic
is trained or how its predictions are used. We study how evaluation criteria
used by the critic affect value estimation and policy optimization in
long-horizon agent tasks.

\subsection{Privileged Information in Actor--Critic Methods}
Asymmetric actor--critic methods let critics use information hidden from
the policy \citep{pinto2017asymmetric}. SWEET-RL uses this design for
step-level feedback in collaborative tasks \citep{zhou2025sweet}, while
\citet{manvi2026token} use other scored rollouts for the same prompt.
Le Critique discusses verifier rubrics but tests reference answers,
solved Sudoku grids, and other rollouts with their rewards
\citep{venkatraman2026critique}. BPCO found that
reference answers improved EV and AIME 2025 accuracy after training on
DeepScaleR, while rubrics raised EV without improving training reward
on OpenRubrics \citep{qi2026best,liu2026openrubrics}.
\citet{wei2026critic} found little change in math accuracy despite higher
EV near the end of responses. Their terminal experiments compared PPO
with GRPO without isolating the effect of giving the PPO critic grading
tests and target states. Thus, direct evidence on the effect of privileged
critic inputs comes mainly from single-response settings. Evaluation
criteria may be especially useful in long-horizon tasks, where sparse,
delayed rewards make intermediate states difficult to evaluate.
To test whether these inputs consistently improve policy performance,
we compare PPO with and without them across three agent domains.
We also examine how switching critics affects within-task trajectory
ranking and policy gradients on fixed trajectories.

\Needspace{6\baselineskip}
\par\endgroup
\setlength{\parskip}{5.5pt plus 2pt}
\section{Preliminaries}
\subsection{Problem Formulation}
We consider long-horizon tasks in which a language model agent makes tool calls
over multiple turns and uses tool outputs to decide what to do next \citep{zhang2025adaptive,he2026neos}.
Let $x$ be the task prompt and $h_0=(x)$ the initial history. At each
step $t$, the actor samples a token $a_t\sim\pi_\theta(\cdot\mid h_t)$
and the history becomes $h_{t+1}=(h_t,a_t,o_{t+1})$. Here, $o_{t+1}$ denotes the tool output following $a_t$ and is empty when no tool call returns an output.
We index only actor-generated tokens. For a trajectory $\tau$ of $T$
tokens, let $r_t$ be the reward after $a_t$ and $\gamma\in[0,1]$ the
discount factor. The return is $G_t=\sum_{k=t}^{T-1}\gamma^{k-t}r_k$.
With a single terminal score $R$, we have $r_{T-1}=R$ and $r_t=0$ for
$t<T-1$. Then $G_t=R$ for all $t<T$ when $\gamma=1$.

\textbf{Clipped policy loss.}
GRPO and PPO use the same clipped surrogate to limit the incentive for
large changes in token probabilities.
Let $\pi_{\mathrm{old}}=\pi_{\theta_{\mathrm{old}}}$ denote the policy that generated the data and
$\rho_t(\theta)=\pi_\theta(a_t\mid h_t)/\pi_{\mathrm{old}}(a_t\mid h_t)$.
Given a fixed advantage $A$ and clipping threshold $\epsilon$, both methods
minimize a loss containing the negative clipped surrogate
\citep{schulman2017proximal,shao2024deepseekmath},
\begin{equation}
  \ell_t(\theta,A)=-\min\!\left\{
    \rho_t(\theta) A,\,
    \operatorname{clip}(\rho_t(\theta),1-\epsilon,1+\epsilon) A
  \right\}.
  \label{eq:clip}
\end{equation}
For the standard objectives below, we average over generated tokens within
each rollout and then over rollouts in a batch $\mathcal B$,
\begin{equation}
  \langle f\rangle_{\mathcal B}
  =\frac{1}{|\mathcal B|}\sum_{i\in\mathcal B}
    \frac{1}{T_i}\sum_{t=0}^{T_i-1} f_{i,t}.
  \label{eq:average}
\end{equation}
Tokens in the prompt and tool outputs enter the history but do not contribute to the loss.
We omit the rollout index inside averages.

\subsection{Group Relative Policy Optimization (GRPO)}
Outcome-based GRPO samples $K$ rollouts for each task and computes the
mean $\bar R$ and standard deviation $s_R$ of their terminal scores
\citep{shao2024deepseekmath}. Every generated token in rollout $i$
receives the same advantage. For $s_R>0$, we use
\begin{equation}
  \bar R=\frac{1}{K}\sum_{j=1}^{K}R_j,\qquad
  s_R^2=\frac{1}{K}\sum_{j=1}^{K}(R_j-\bar R)^2,\qquad
  \widehat A^{\mathrm{GRPO}}_{i,t}=\frac{R_i-\bar R}{s_R}.
  \label{eq:grpo}
\end{equation}
We take the advantage to be zero when $s_R=0$. GRPO requires no learned
critic. Its loss includes a sampled KL penalty relative to a reference
policy $\pi_{\mathrm{ref}}$ held fixed during the update,
\begin{equation}
  \mathcal L_{\mathrm{GRPO}}(\theta)=
  \left\langle \ell_t(\theta,\widehat A^{\mathrm{GRPO}}_t)
   +\beta\big(q_t-\log q_t-1\big)\right\rangle_{\mathcal B},
  \qquad q_t=\frac{\pi_{\mathrm{ref}}(a_t\mid h_t)}{\pi_\theta(a_t\mid h_t)}.
  \label{eq:grpo-loss}
\end{equation}
The coefficient $\beta\geq 0$ controls the reference penalty.

\Needspace{7\baselineskip}
\subsection{Proximal Policy Optimization (PPO)}
Let $V_\phi$ denote the critic with parameters $\phi$, and let
$v_t=V_{\phi_{\mathrm{old}}}(h_t)$ denote the value estimate from the
pre-update critic. For complete episodes, we set $v_T=0$
\citep{schulman2017proximal}. Generalized advantage
estimation (GAE) \citep{schulman2015high} combines temporal difference errors with trace parameter $\lambda\in[0,1]$,
\begin{equation}
  \delta_t=r_t+\gamma v_{t+1}-v_t,\qquad
  A_t(\lambda)=\sum_{k=t}^{T-1}(\gamma\lambda)^{k-t}\delta_k .
  \label{eq:gae}
\end{equation}
We hold $\widehat A_t=A_t(\lambda_{\mathrm{GAE}})$ and
$y_t=v_t+A_t(\lambda_{\mathrm{target}})$ fixed during each update.
Writing $H_t$ for the entropy of $\pi_\theta(\cdot\mid h_t)$, the
standard PPO losses are
\begin{equation}
  \begin{aligned}
    \mathcal L_{\mathrm{actor}}(\theta)
      &=\left\langle \ell_t(\theta,\widehat A_t)-c_H H_t\right\rangle_{\mathcal B},\\
    \mathcal L_{\mathrm{value}}(\phi)
      &=\tfrac12\left\langle \big(V_\phi(h_t)-y_t\big)^2\right\rangle_{\mathcal B},\\
    \mathcal L_{\mathrm{PPO}}(\theta,\phi)
      &=\mathcal L_{\mathrm{actor}}(\theta)+c_V\mathcal L_{\mathrm{value}}(\phi).
  \end{aligned}
  \label{eq:ppo-loss}
\end{equation}
Here $c_V$ weights value regression and $c_H$ controls the optional entropy
bonus. For complete episodes with both $\lambda$ parameters set to one,
the sum in Equation~\eqref{eq:gae} telescopes to $A_t(1)=G_t-v_t$
because $v_T=0$. Hence $y_t=G_t$ and $\widehat A_t=G_t-v_t$.

\Needspace{9\baselineskip}
\section{Privileged Critics for Complex Agent Tasks}
\label{sec:method}

The key idea of Privileged PPO is to provide the critic with the task
evaluation criteria already used to compute terminal rewards. By conditioning
value estimates on both the interaction history and evaluation criteria,
Privileged PPO allows these criteria to influence policy learning through
advantage estimation, while leaving the actor's inputs and reward computation
unchanged.

\subsection{The challenge of value estimation in complex agent tasks}
\label{sec:value-challenge}

On single-response OpenRubrics tasks, grading rubrics improved critic EV
without increasing reward \citep{qi2026best,liu2026openrubrics}.
In Le Critique, \citet{venkatraman2026critique} found the largest gain
from privileged inputs in multi-turn Sudoku. The solved grid lets the
critic check each move against a known solution. The authors discussed
verifier rubrics but did not evaluate them. A rubric specifies how to
score an outcome and can award credit for different valid solutions.
\citet{wei2026critic} used grading tests and target states for terminal
agents but reported a privileged-input ablation only for mathematics.
The contribution of evaluation criteria to policy learning in long-horizon
agent tasks therefore remains unclear.
Building on these studies, we investigate whether giving the critic access
to evaluation criteria improves policy performance and sample efficiency
across three long-horizon agent domains, and how changes in value estimates
affect the advantages and policy gradients that guide actor updates.

In these tasks, the critic must assess progress across many decisions
without intermediate rewards. A tool output may confirm that one
requirement is met while leaving others unresolved. Explicit criteria
help the critic relate evidence from successive turns to the final score.

Throughout this section, we consider complete episodes with a single
terminal reward $R$ and $\gamma=1$. Under policy $\pi$, the standard
critic estimates the value of the interaction history $h_t$,
\begin{equation}
 V^\pi(h_t)=\mathbb E_\pi[R\mid h_t].
\label{eq:history-value}
\end{equation}
Estimating this value from the interaction history alone poses three challenges.
\begin{enumerate}
\setlength{\itemsep}{2pt}
\setlength{\parskip}{0pt}
\item \textbf{Identifying what the evaluator checks.}
A request may state the goal without specifying how the evaluator scores
the result. For example, a user may ask for a
report on market trends without specifying that the evaluator will check
the accuracy of the figures, the credibility of the sources, and whether
the evidence supports the conclusions.
\item \textbf{Assessing intermediate progress.}
Without intermediate rewards, the critic must judge how much a local
success contributes to the overall task. For example, a patch may pass
the tests run by the agent while still missing an edge case or breaking
previously working functionality.
\item \textbf{Predicting future actions and tool outputs.}
Even when progress is clear, the outcome can depend on how the agent
responds to subsequent tool outputs. For example, after installing all required
packages on a server, the agent may still fail to deploy the service
because it misconfigures a dependency or lacks permission to start it.
\end{enumerate}

Explicit evaluation criteria provide the critic with a clearer basis for
assessing intermediate progress and estimating the expected terminal
reward throughout the interaction.

\subsection{Privileged value estimation}

The evaluator assigns a terminal reward to each complete trajectory
$\tau$ based on task-specific evaluation criteria. Let $Z$ denote these
criteria across tasks and $z$ their realization for a particular task,
such that $R=\mathcal R(\tau,z)$.
Following prior work on asymmetric actor--critic methods
\citep{pinto2017asymmetric,venkatraman2026critique,qi2026best}, we use
$z$ as privileged information for the critic during training.
The actor observes only the interaction history $h_t$, while the
privileged critic uses both $h_t$ and $z$ (Figure~\ref{fig:critic}) to estimate
\[
 V^\pi(h_t,z)=\mathbb E_\pi[R\mid h_t,Z=z].
\]
\newpage
\begingroup
\setlength{\intextsep}{13pt}
\captionsetup{skip=4pt}
\begin{figure}[H]
\centering
\includegraphics[width=\linewidth]{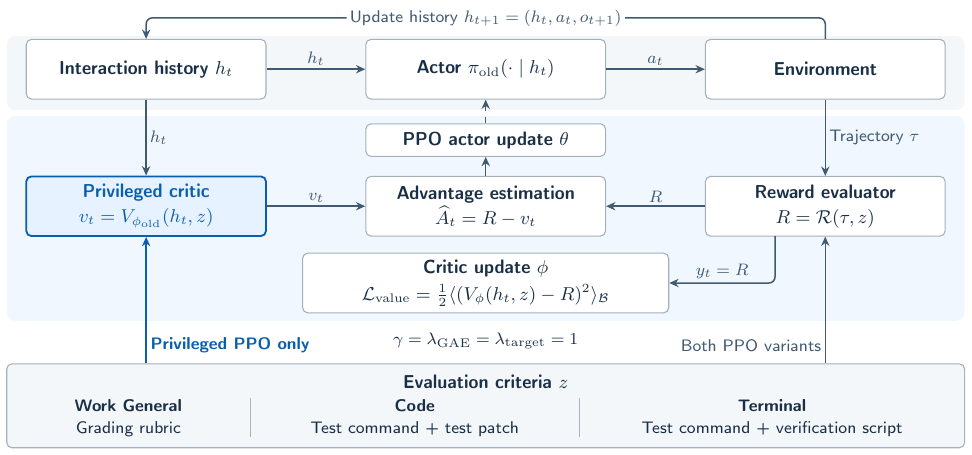}
\caption{\textbf{Standard PPO and Privileged PPO.}
Both use the same evaluation criteria to compute the terminal reward.
Only the privileged critic receives these criteria as input.}
\label{fig:critic}
\end{figure}

\endgroup
\begingroup
\linespread{1.06}\selectfont
\setlength{\parskip}{9pt plus 1pt}

In our PPO setup, the actor and critic are separate models. The critic
influences policy learning through advantage estimation, so the actor
does not need $z$ at inference time. We obtain $z$ directly
from the task definition, requiring neither additional rollouts nor
changes to the scoring procedure.

\textbf{Privileged advantage estimation.}
Privileged PPO changes the information available to the baseline while
preserving the timing of each value estimate. For each token
$a_t\sim\pi_{\mathrm{old}}(\cdot\mid h_t)$, the frozen baseline
$v_t=V_{\phi_{\mathrm{old}}}(h_t,z)$ uses the same pre-token history
$h_t$ as the actor, together with $z$. The specification is fixed before the
episode and excludes the evaluator's verdict on this rollout. When the agent runs a test, the resulting
tool output enters only subsequent histories.
Both variants use Equations~\eqref{eq:gae} and~\eqref{eq:ppo-loss}.
In Privileged PPO, both the frozen and trainable critics use $z$ as input.
Let $v_t^{\mathrm{std}}=V^{\mathrm{std}}_{\phi_{\mathrm{old}}}(h_t)$
and $v_t^{\mathrm{priv}}=V^{\mathrm{priv}}_{\phi_{\mathrm{old}}}(h_t,z)$,
where each variant uses its own frozen parameters. With
$\lambda_{\mathrm{GAE}}=\lambda_{\mathrm{target}}=1$, both value targets
equal $R$ and the advantages are
\begin{equation}
 \widehat A_t^{\mathrm{std}}=R-v_t^{\mathrm{std}},\qquad
 \widehat A_t^{\mathrm{priv}}=R-v_t^{\mathrm{priv}}.
 \label{eq:priv-advantages}
\end{equation}
Even when the terminal reward remains unchanged, conditioning the critic
on evaluation criteria can alter the advantages assigned to actions
throughout the trajectory and thereby influence policy updates.

\textbf{Task-specific inputs.}
Each domain's evaluation criteria tell the critic which parts of the
interaction history matter for the final score (Table~\ref{tab:inputs}).
In Work General, a rubric identifies the
individual claims or deliverables that earn credit. In Code, the test
command selects the checks and the test patch specifies expected behavior,
including edge cases the issue description may never mention. In Terminal,
the verification script identifies properties of the final environment
that a successful command alone may leave unresolved.
We use these criteria without additional preprocessing.

\begin{table}[H]
\centering\small
\setlength{\tabcolsep}{9pt}
\renewcommand{\arraystretch}{1.3}
\caption{How each domain evaluates a rollout and which evaluation criteria the privileged critic receives.}
\label{tab:inputs}
\begin{tabular*}{1.0\linewidth}{@{\extracolsep{\fill}\hspace{\tabcolsep}}lll}
\toprule
Domain & Evaluation method & Privileged information $z$ \\
\midrule
Work General & Rubric-based grading & Grading rubric \\
Code & Functional testing & Test command and test patch \\
Terminal & Environment verification & Test command and verification script \\
\bottomrule
\end{tabular*}
\end{table}

\par\endgroup
\begingroup
\linespread{1.07}\selectfont
\setlength{\parskip}{7pt plus 1pt}
\subsection{Theoretical analysis}
\label{sec:insights}

\textbf{Why can privileged information improve value estimation?}
Evaluation criteria can improve value estimation by revealing information
about the final reward that the critic cannot infer from the interaction
history alone.
To model the critic's limited ability to extract information from the full
history $h_t$ in Equation~\eqref{eq:history-value}, we consider a fixed
representation $U_t=\psi(h_t)$. We hold the policy $\pi_{\mathrm{old}}$
and the task sampling distribution fixed. At a fixed step $t$, condition throughout
on reaching that step. Define the ideal values
$V_t=\mathbb E[R\mid U_t]$ and $V_t^Z=\mathbb E[R\mid U_t,Z]$.
Their difference $\Delta_t=V_t^Z-V_t$ is the part of the expected
return that the criteria reveal beyond $U_t$.

Since $\Delta_t=\mathbb E[R-V_t\mid U_t,Z]$, conditioning the product
below on $(U_t,Z)$ gives
\begin{equation}
 \mathbb E[(R-V_t)\Delta_t]=\mathbb E[\Delta_t^2]\geq 0.
 \label{eq:criteria-gain}
\end{equation}
The inequality is strict exactly when $\Pr(V_t^Z\ne V_t)>0$.
Thus, whenever the criteria change the conditional mean, the correction
predicts some of the return left unexplained by the history representation.

\begingroup
\setlength{\abovedisplayskip}{11pt plus 2pt minus 3pt}
\setlength{\belowdisplayskip}{11pt plus 2pt minus 3pt}
\setlength{\abovedisplayshortskip}{4pt}
\setlength{\belowdisplayshortskip}{8pt}
To examine how the value correction relates to returns across and within
tasks, we decompose their covariance by task identity $\mathcal T$. Since
$\mathbb E[\Delta_t\mid U_t]=0$, Equation~\eqref{eq:criteria-gain} gives
$\mathbb E[\Delta_t^2]=\operatorname{Cov}(R,\Delta_t)$. By the law of total covariance,
\[
 \mathbb E[\Delta_t^2]=
 \underbrace{\operatorname{Cov}\!\left(\mathbb E[R\mid\mathcal T],
 \mathbb E[\Delta_t\mid\mathcal T]\right)}_{\text{between tasks}}
 +\underbrace{\mathbb E[\operatorname{Cov}(R,\Delta_t\mid\mathcal T)]}
 _{\text{within tasks}}.
\]
The first term relates each task's mean return to its mean value correction.
The second measures how the correction varies with return across attempts
at the same task. Either term can be negative even though their sum is nonnegative.
Appendix~\ref{app:covariance} gives the derivation.

\Needspace{6\baselineskip}
\textbf{How does privileged information reshape the actor's policy gradient?}
Privileged information can reshape the actor's policy gradient by changing
the overall learning signal assigned to individual trajectories, even when
their terminal rewards remain unchanged.
To isolate the effect
of changing the critic, we compare the two learned critics on the same rollouts
with the actor fixed.

At the start of a PPO update, we consider the average policy gradient over the action tokens in each rollout.
For rollout $i$, let bars denote averages over its $T_i$ action tokens
and write $s_{it}=\nabla_\theta\log\pi_\theta(a_{it}\mid h_{it})
|_{\theta=\theta_{\mathrm{old}}}$. At this point the probability ratio
is one and clipping is inactive. With raw advantages, the negative gradient
of the policy loss in Equation~\eqref{eq:clip}, averaged over rollout $i$, is
$g_i^j=\overline{\widehat A_{it}^j s_{it}}$ for critic
$j\in\{\mathrm{std},\mathrm{priv}\}$. Since both critics use the same
terminal reward, the advantage correction is the negative of the change
in predicted value. By Equation~\eqref{eq:priv-advantages},
$d_{it}=\widehat A_{it}^{\mathrm{priv}}-\widehat A_{it}^{\mathrm{std}}
=v_{it}^{\mathrm{std}}-v_{it}^{\mathrm{priv}}$.
The change in the ascent direction is therefore
\begin{equation}
 g_i^{\mathrm{priv}}-g_i^{\mathrm{std}}
 =\frac{1}{T_i}\sum_{t=0}^{T_i-1} d_{it}s_{it}.
 \label{eq:gradient-shift}
\end{equation}

To examine the overall feedback for trajectory $i$, we write
$d_{it}=\bar d_i+(d_{it}-\bar d_i)$. By Equation~\eqref{eq:gradient-shift},
the mean advantage correction $\bar d_i$ shared across the trajectory
contributes the following term to the gradient change.
\begin{equation}
 \bar d_i\,\bar s_i
 =\bar d_i\left.\nabla_\theta
 \left[\frac{1}{T_i}\sum_{t=0}^{T_i-1}
 \log\pi_\theta(a_{it}\mid h_{it})\right]\right|_{\theta=\theta_{\mathrm{old}}}.
 \label{eq:trajectory-mean-correction}
\end{equation}
A positive mean advantage correction encourages the actor to increase
the mean log probability of the sampled actions, whereas a negative
correction encourages the opposite. By assigning different corrections
to individual trajectories, privileged critics can therefore change
their relative contributions to the policy gradient.

\par\endgroup
\par\endgroup
\newcommand{\basemodel}{MiMo-V2.6-Distill-Qwen-9B}
\Needspace{6\baselineskip}
\section{Experiments}
\label{sec:experiments}
\begingroup
\setlength{\intextsep}{5pt}
\captionsetup[figure]{skip=4pt}
\captionsetup[table]{skip=4pt}

\subsection{Experimental setup}
\textbf{Models and baselines.}
We use Dressage~\citep{huang2026dressage} for multi-turn agent rollouts
and PPO training. Within each domain, Standard PPO and Privileged PPO
start from \basemodel{}~\citep{qiao2026mimo} and use the same evaluation criteria to compute
rewards. Only the privileged critic uses these criteria as inputs. We report
the base model's scores for reference and include GRPO as a training
reward baseline for Work General (Appendix~\ref{app:work-grpo}).

\textbf{Training data and settings.}
We train separate agents on three task collections with different forms
of feedback. We use the General and Code subsets of
\href{https://huggingface.co/datasets/XiaomiMiMo/MiMo-V2.6-RL-oss}{MiMo-V2.6-RL-oss}
for rubric-graded knowledge work and software engineering tasks scored
by executable tests, respectively. For Terminal, we use TMax
\citep{ivison2026tmax}, where scripts verify the environment after the
agent finishes. Both PPO variants use a 10-step critic warm-up
(Table~\ref{tab:ppo-config}) and a single terminal reward $R\in[0,1]$.
With $\gamma=\lambda_{\mathrm{GAE}}=\lambda_{\mathrm{target}}=1$,
the value target is $R$ throughout each complete episode. Following BPCO
\citep{qi2026best}, we use a bounded critic in both PPO variants to
constrain value predictions to $(0,1)$. Appendix~\ref{app:bounded-ev} compares early
critic learning with and without this constraint in a pilot experiment.

\begin{table}[H]
\centering\small
\setlength{\tabcolsep}{9pt}
\renewcommand{\arraystretch}{1.05}
\caption{Hyperparameters shared by Standard PPO and Privileged PPO across all three domains.}
\label{tab:ppo-config}
\begin{tabular*}{0.56\linewidth}{@{\extracolsep{\fill}\hspace{\tabcolsep}}lr}
\toprule
Hyperparameter & Value \\
\midrule
Rollout batch size & 128 \\
Rollouts per prompt & 1 \\
Actor learning rate & \texttt{1e-6} \\
Critic learning rate & \texttt{1e-5} \\
Discount factor $\gamma$ & 1 \\
GAE $\lambda_{\mathrm{GAE}}$ & 1 \\
Value target $\lambda_{\mathrm{target}}$ & 1 \\
Critic output range & $(0,1)$ \\
Critic warm-up steps & 10 \\
\bottomrule
\end{tabular*}
\end{table}

\textbf{Evaluation benchmarks and metrics.}
We use \mbox{$\mathrm{EV}=1-\operatorname{Var}(R-v_t)/\operatorname{Var}(R)$},
where $R$ is the terminal reward and $v_t$ is the critic's prediction before token $t$.
We average reward and EV over the common training interval (Table~\ref{tab:training-gains}).
For Work General, \href{https://github.com/Job-Bench/job-bench-eval}{JobBench}
assesses professional deliverables and
\href{https://arxiv.org/abs/2603.08655}{OfficeQA Pro v1} tests multi-document reasoning.
For Code, \href{https://openai.com/index/introducing-swe-bench-verified/}{SWE-bench Verified}
and \href{https://github.com/scaleapi/SWE-bench_Pro-os}{SWE-bench Pro}
evaluate code patches. For Terminal,
\href{https://www.tbench.ai/news/terminal-bench-2-1}{Terminal-Bench 2.1}
tests task completion in a shell.

\Needspace{12\baselineskip}
\subsection{How do privileged critics affect policy learning?}
\label{sec:single}
We compare Standard PPO and Privileged PPO on benchmarks
(Table~\ref{tab:benchmarks}) and track training reward and critic EV
within each domain (Figures~\ref{fig:work}--\ref{fig:terminal}).
For benchmark evaluation, we use the step 160 checkpoints for Work General
and the step 150 checkpoints for Code and Terminal.
Appendix~\ref{app:cases} compares the two policies on one task from each domain and examines how both critics score the same attempts.

\begin{table}[H]
\centering\small
\setlength{\tabcolsep}{5pt}
\renewcommand{\arraystretch}{1.09}
\caption{Benchmark scores by domain. Base denotes \basemodel{}.}
\label{tab:benchmarks}
\color{black}
\begin{tabular*}{1.0\linewidth}{@{\extracolsep{\fill}\hspace{\tabcolsep}}lcccc}
\toprule
\textbf{Benchmark} & \textbf{Base} & \textbf{Standard PPO} & \textbf{Privileged PPO} & \textbf{Gain} \\
\midrule
\rowcolor{black!7}
\multicolumn{5}{l}{\textbf{Work General}} \\
JobBench~{\scriptsize\citep{li2026jobbench}} & 17.1 & 19.2 & \textbf{22.2} & $+3.0$ \\
OfficeQA Pro v1~{\scriptsize\citep{opsahl2026officeqa}} & 21.1 & 25.6 & \textbf{26.3} & $+0.8$ \\
\midrule
\rowcolor{black!7}
\multicolumn{5}{l}{\textbf{Code}} \\
SWE-bench Verified~{\scriptsize\citep{jimenez2024swe}} & 64.2 & 65.6 & \textbf{66.6} & $+1.0$ \\
SWE-bench Pro~{\scriptsize\citep{deng2025swe}} & 45.0 & 46.2 & \textbf{47.6} & $+1.4$ \\
\midrule
\rowcolor{black!7}
\multicolumn{5}{l}{\textbf{Terminal}} \\
Terminal-Bench 2.1~{\scriptsize\citep{merrill2026terminal}} & 36.0 & 49.4 & \textbf{52.8} & $+3.4$ \\
\bottomrule
\end{tabular*}
\end{table}

\setlength{\intextsep}{11pt}
\captionsetup[figure]{skip=7pt}
\linespread{1.035}\selectfont
\subsubsection{Work General: grading rubrics}
When the critic uses the grading rubric, both mean critic EV and
the actor's performance on new tasks improve. Both policies earn higher rubric
scores as training progresses, with Privileged PPO leading for most
of the run (Figure~\ref{fig:work}). Over the common training interval, mean EV increases by
0.035 and mean reward by 0.019 relative to Standard PPO.
At step 160, Privileged PPO outperforms Standard PPO by 3.02 points on
JobBench and 0.76 points on OfficeQA Pro v1 (Table~\ref{tab:benchmarks}).

\begin{figure}[!htbp]
    \centering
    \includegraphics[width=\linewidth]{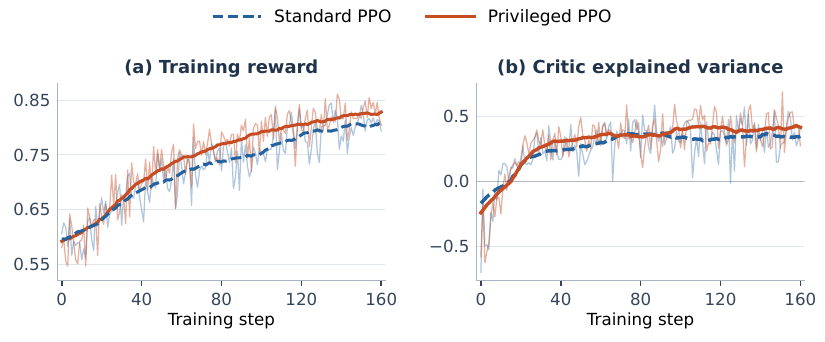}\caption{\textbf{Work General.} Training reward and critic EV on MiMo General.}
    \label{fig:work}
  \end{figure}

\subsubsection{Code: functional tests}
When the critic uses the test command and test patch, the actor's coding
success rate rises despite a modest gain in mean critic EV.
Privileged PPO achieves a higher average success rate than Standard PPO
in both the middle and later stages of training (Figure~\ref{fig:code}). Across the common training interval, mean EV
increases by 0.013 and the training success rate by 2.6 percentage
points. Privileged PPO outperforms Standard PPO by 1.00 point on
SWE-bench Verified. On SWE-bench Pro, the score rises from 46.2 to 47.6,
a gain of 1.4 points (Table~\ref{tab:benchmarks}).

\begin{figure}[!htbp]
    \centering
    \includegraphics[width=\linewidth]{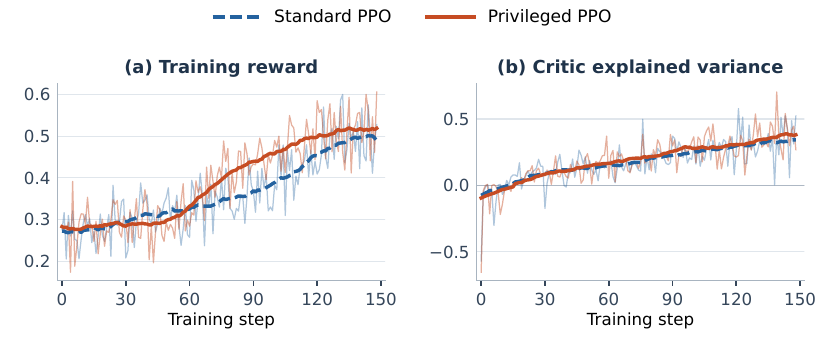}\caption{\textbf{Code.} Training reward and critic EV on MiMo Code.}
    \label{fig:code}
  \end{figure}

\subsubsection{Terminal: environment verification scripts}
Terminal shows the largest gains in both mean critic EV and training
reward across the three domains. On TMax, providing the verification
procedure to the critic raises mean EV by 0.048 and the training
success rate by 5.7 percentage points (Figure~\ref{fig:terminal}).
On Terminal-Bench 2.1,
Privileged PPO outperforms Standard PPO by 3.37 points (Table~\ref{tab:benchmarks}).

\begin{figure}[!htbp]
    \centering
    \includegraphics[width=\linewidth]{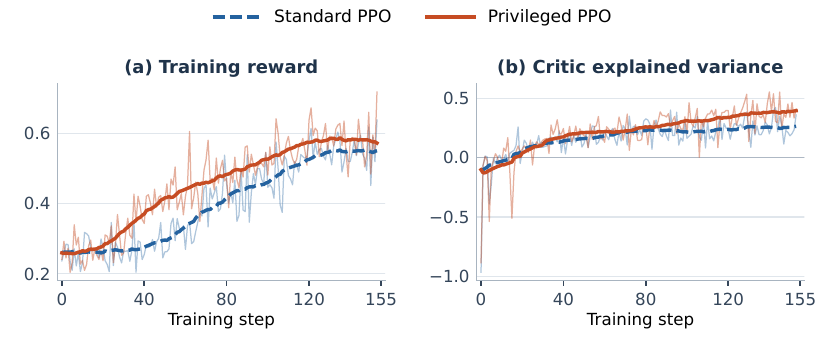}\caption{\textbf{Terminal.} Training reward and critic EV on TMax.}
    \label{fig:terminal}
  \end{figure}
\endgroup

\Needspace{6\baselineskip}
\setlength{\intextsep}{5pt}
\setlength{\textfloatsep}{6pt}
\begingroup\linespread{0.96}\selectfont
\subsection{Analysis and Findings}
\label{sec:findings}

\newcommand{\analysisquestion}[1]{\par\addvspace{.6\baselineskip}\Needspace{4\baselineskip}\noindent\textbf{#1}\par\nobreak}
\analysisquestion{Does privileged information improve both value estimation and policy learning across domains?}
Privileged PPO achieves higher mean critic EV and training reward
in all three domains (Figures~\ref{fig:work}--\ref{fig:terminal},
Table~\ref{tab:training-gains}).
Across all five benchmarks, the gains range from 0.76 to 3.37 points
(Table~\ref{tab:benchmarks}). These gains require only a simple
modification to the critic's input, with no additional training rollouts
or changes to the actor's inference procedure. The evaluation criteria
are provided exclusively to the critic.

As Table~\ref{tab:training-gains} shows, the gain in mean EV is nearly
three times as large in Work General as in Code, yet the gain in mean
training reward is smaller.

\begin{table}[H]
\centering\small
\captionsetup{width=\linewidth,justification=justified,singlelinecheck=false}
\caption{Mean training reward and critic EV. Gains are computed before rounding.}
\label{tab:training-gains}
\setlength{\tabcolsep}{3pt}
\renewcommand{\arraystretch}{1.13}
\begin{tabular*}{\linewidth}{@{\extracolsep{\fill}\hspace{\tabcolsep}}lcccccc}
\toprule
& \multicolumn{3}{c}{\textbf{Training reward}} & \multicolumn{3}{c}{\textbf{Critic EV}} \\
\cmidrule(lr){2-4}\cmidrule(lr){5-7}
\textbf{Domain} & Standard & Privileged & Gain & Standard & Privileged & Gain \\
\midrule
Work General & 0.7206 & \textbf{0.7400} & $+0.0195$ & 0.2568 & \textbf{0.2916} & $+0.0348$ \\
Code & 0.3643 & \textbf{0.3908} & $+0.0264$ & 0.1782 & \textbf{0.1912} & $+0.0129$ \\
Terminal & 0.3937 & \textbf{0.4506} & $+0.0569$ & 0.1668 & \textbf{0.2145} & $+0.0477$ \\
\bottomrule
\end{tabular*}
\end{table}

\Needspace{10\baselineskip}
\analysisquestion{Does privileged information improve training sample efficiency?}
Privileged PPO reached the training reward target with fewer rollouts
in all three domains (Figure~\ref{fig:efficiency}). The reduction was
13.25\% in Work General, 18.71\% in Code, and 10.37\% in Terminal.
The largest saving was in Code, where Privileged PPO needed 16,128 rollouts
compared with 19,840 for Standard PPO.

For each domain, we set the target to Standard PPO's trailing 20-step
mean reward at step 160 for Work General and step 150 for Code and
Terminal. We record the first of five
consecutive steps at which this moving average meets or exceeds the
unrounded target. Each curve extends through the reference checkpoint
or the first qualifying step, whichever comes later. We count all rollouts before filtering,
including critic warm-up. Appendix~\ref{app:efficiency} examines sensitivity to
the averaging window and reports mean rewards over the next 20 steps
after Privileged PPO first qualifies.

\begin{figure}[!htbp]
\centering
\captionsetup{font=small,skip=4pt}
\includegraphics[width=.92\linewidth]{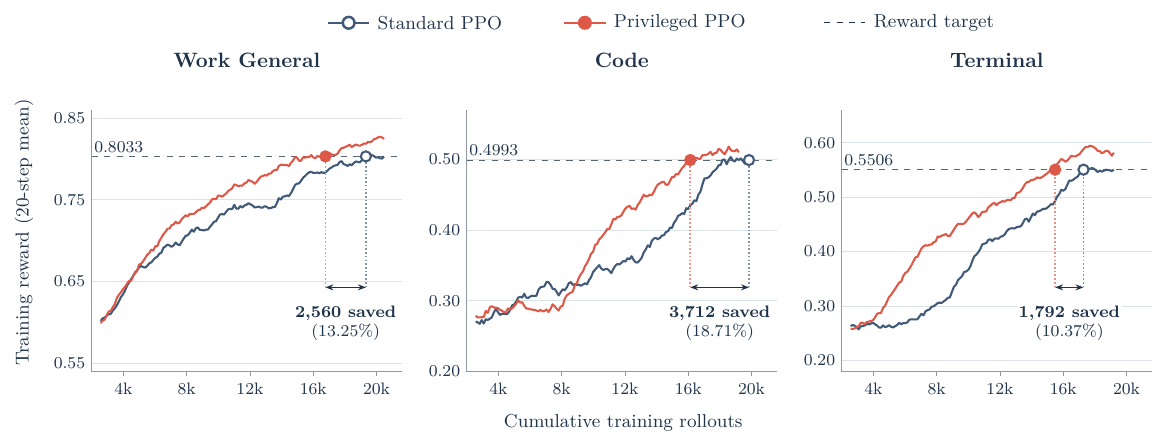}
\caption{\textbf{Training sample efficiency across domains.}
Circles mark when each method first meets the reward target.
Arrows show the number and percentage of rollouts saved.}
\label{fig:efficiency}
\end{figure}

\Needspace{5\baselineskip}
\analysisquestion{Does privileged information improve within-task trajectory ranking?}
The privileged critic achieves higher within-task ranking accuracy than the
standard critic in all three domains under all three comparisons
(Table~\ref{tab:ranking}). When we average critic values over all agent-generated
tokens, ranking accuracy rises from 63.5\% with the standard critic to
78.4\% with the privileged critic across all 384 pairs.
These results show that the privileged critic better distinguishes
successful from failed attempts at the same task in Code and Terminal,
and higher-scoring from lower-scoring attempts in Work General.

To study within-task differences (Section~\ref{sec:insights}), we compare
two attempts at the same task. A ranking is correct if the critic assigns
a higher score to the attempt with the higher terminal reward.
At step 150, we evaluate all three strategies on the same 128 trajectory
pairs per domain (Appendix~\ref{app:ranking}).

\begingroup
\setlength{\intextsep}{5pt}
\setlength{\textfloatsep}{9pt}
\setlength{\parskip}{3pt}
\captionsetup[figure]{font=small,skip=4pt}
\Needspace{6\baselineskip}
We distinguish token-level actions from agent turns. An agent turn is a
contiguous sequence of tokens generated by the agent. We number turns
from one and denote the number of turns in trajectory $i$ by $N_i$.
\emph{Final} uses the critic value immediately before the first token of
the final turn in each trajectory. \emph{Matched} uses the critic value
immediately before the first token of turn $k$ in both trajectories,
where $k=\min(N_1,N_2)$. \emph{Mean} averages the critic values over
all agent-generated tokens in each trajectory.

\begin{table}[H]
\centering\small
\captionsetup{font=small,skip=4pt,width=\linewidth,justification=justified,singlelinecheck=false}
\caption{Within-task ranking accuracy at step 150.
Gains are absolute differences in percentage points (pp) computed before
rounding.}
\label{tab:ranking}
\setlength{\tabcolsep}{3pt}
\renewcommand{\arraystretch}{1.08}
\begin{tabular*}{\linewidth}{@{\extracolsep{\fill}}lccccccc@{}}
\toprule
& \multicolumn{2}{c}{Before final turn (\%)} &
\multicolumn{2}{c}{Mean value (\%)} &
\multicolumn{3}{c}{Gain over standard (pp)} \\
\cmidrule(lr){2-3}\cmidrule(lr){4-5}\cmidrule(l){6-8}
Domain & Std. & Priv. & Std. & Priv. & Final & Matched & Mean \\
\midrule
Work General & 69.9 & 76.6 & 68.8 & 80.5 & $+6.6$ & $+5.5$ & $+11.7$ \\
Code & 60.5 & 78.1 & 55.5 & 77.3 & $+17.6$ & $+16.0$ & $+21.9$ \\
Terminal & 65.2 & 82.0 & 66.4 & 77.3 & $+16.8$ & $+3.9$ & $+10.9$ \\
\bottomrule
\end{tabular*}
\end{table}

\begin{figure}[!htbp]
\centering
\includegraphics[width=.92\linewidth]{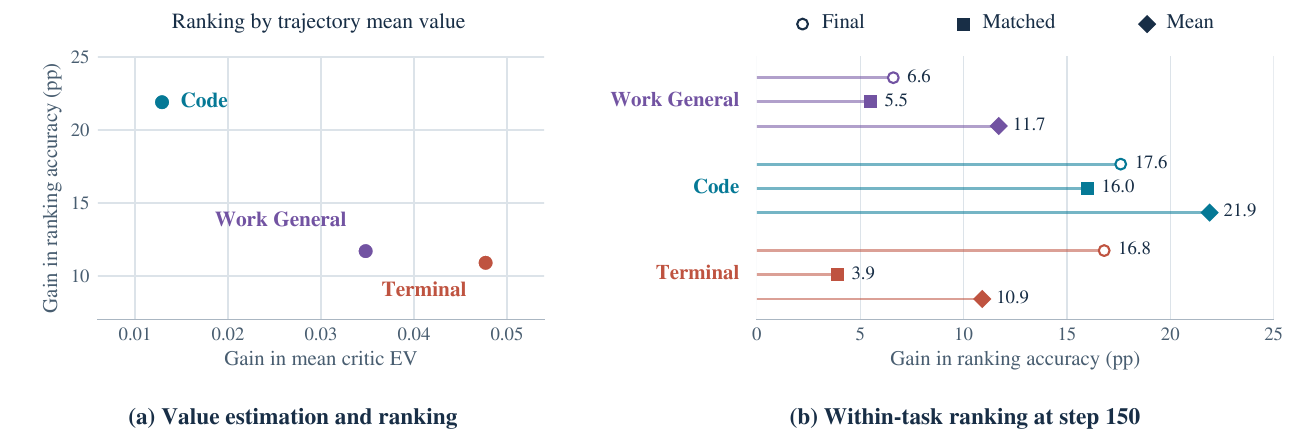}
\caption{\textbf{Within-task ranking gains over Standard PPO at step 150.}
(a) Mean critic EV gain over training versus ranking accuracy gain under
\emph{Mean}. (b) Ranking accuracy gains under all three strategies.}
\label{fig:domain-profile}
\end{figure}

Code shows the smallest gain in mean critic EV ($+0.0129$) but the largest
gain in ranking accuracy under \emph{Mean} ($+21.9$ percentage points,
Figure~\ref{fig:domain-profile}a). Code also leads under \emph{Final}
and \emph{Matched} (Figure~\ref{fig:domain-profile}b). These results highlight
the complementary roles of EV and within-task ranking accuracy in
evaluating critic quality.

\analysisquestion{How does privileged information reshape the actor's learning signals?}
Most of the change in raw advantages comes from shifts in the mean
advantage of each trajectory. At step 150, we evaluated both critics on
the same trajectories sampled by the standard actor in each domain,
without filtering by reward (Appendix~\ref{app:replay-measures}). With equal weight assigned to each trajectory,
shifts in trajectory means account for 76.2\% of the mean squared change
in raw advantages in Work General,
83.5\% in Code, and 76.5\% in Terminal.

\setlength{\parskip}{4pt}
In a separate gradient replay experiment, zero-reward attempts account for a larger share of the batch gradient
projection under the privileged critic in all three domains
(Figure~\ref{fig:gradient-projection}). The mean share rises from 61.51\%
to 83.54\% in Work General, from 58.44\% to 85.27\% in Code, and from
72.73\% to 95.93\% in Terminal.

In Code and Terminal, the share increases in every replay batch.
At step 150, switching critics on the same trajectories also increases
the mean gradient norm of failed attempts by 28.5\% in Code and 35.1\%
in Terminal, while gradients on successful attempts weaken.

On failed attempts ($R=0$), higher value estimates give tokens more negative
weights in the policy gradient (Section~\ref{sec:insights}, Equation~\eqref{eq:gradient-shift}).
Stronger negative feedback may discourage the actor from repeating
unsuccessful strategies and leave more probability mass for alternatives.
Prior work on mathematical reasoning has reported similar findings.
Penalizing incorrect responses can redistribute probability mass toward
other plausible solutions and improve reasoning performance
\citep{zhu2026surprising}, while encouraging the exploration of new
reasoning paths \citep{tang2026rethinking}.

\begin{figure}[!htbp]
\centering
\resizebox{.92\linewidth}{!}{\definecolor{gblue}{HTML}{24629F}
\definecolor{ggray}{HTML}{65748C}
\definecolor{gink}{HTML}{182E46}
\definecolor{grule}{HTML}{DCE3EA}
\begin{tikzpicture}[x=1cm,y=1cm,font=\rmfamily\footnotesize,text=gink,>=Stealth]
\definecolor{gfail}{HTML}{BF5340}
\def\projectiondata{1.19/Work General/61.51/83.54,3.57/Code/58.44/85.27,5.95/Terminal/72.73/95.93}
\foreach \x/\name in {1.05/Standard,4.03/Privileged}{
  \node[font=\rmfamily\footnotesize\bfseries] at (\x,3.72) {\name};
}
\foreach \pos/\domain/\std/\priv [count=\row] in \projectiondata {
  \pgfmathsetmacro{\base}{3.94-1.17*\row}
  \node[anchor=south,inner sep=0pt,font=\rmfamily\scriptsize] at (2.54,\base+.29) {\domain};
  \foreach \left/\share in {-.14/\std,2.84/\priv}{
    \begin{scope}[shift={(\left,\base)}]
      \pgfmathsetmacro{\footx}{2.38*\share/100}
      \fill[gfail!9] (0,0)--(\footx,.44)--(\footx,0)--cycle;
      \draw[ggray,densely dashed,thin] (\footx,.44)--(\footx,-.13);
      \draw[-{Stealth[length=3.2pt]},gfail,line width=.95pt] (0,0)--(\footx,.44);
      \draw[-{Stealth[length=3.2pt]},ggray,line width=.85pt] (\footx,.44)--(2.38,0);
      \draw[-{Stealth[length=3.2pt]},gink,line width=.85pt] (0,0)--(2.38,0);
      \draw[grule,line width=1.45pt] (0,-.13)--(2.38,-.13);
      \draw[gfail,line width=1.45pt] (0,-.13)--(\footx,-.13);
      \node[below,inner sep=1.4pt,font=\rmfamily\scriptsize,text=gfail] at (1.19,-.13) {\share\%};
    \end{scope}
  }
}
\definecolor{std}{HTML}{405A78}
\definecolor{priv}{HTML}{DE5848}
\definecolor{wg}{HTML}{7253A2}
\definecolor{code}{HTML}{057996}
\definecolor{term}{HTML}{BF5340}
\begin{scope}[shift={(6.65,.13)}]
\tikzset{stdbar/.style={draw=std,fill=std!9,line width=.45pt},privbar/.style={draw=priv,fill=priv!65,line width=.45pt}}
\foreach \tick in {0,25,50,75,100}{
\draw[grule,line width=.35pt](0,\tick*.029)--(7.14,\tick*.029);
\node[left,font=\scriptsize,text=std] at (0,\tick*.029){\tick};}
\foreach \x/\sty/\name in {.92/stdbar/Standard PPO,3.92/privbar/Privileged PPO}{
\draw[\sty](\x,3.5) rectangle ++(.31,.18);
\node[right,font=\scriptsize] at (\x+.35,3.59){\name};}
\foreach \x/\name/\l/\r [count=\n] in \projectiondata{
\ifcase\n\or\def\dc{wg}\or\def\dc{code}\or\def\dc{term}\fi
\node[below,text=gink,font=\bfseries\scriptsize] at (\x,0){\name};
\foreach \off/\val/\sty in {-.4/\l/stdbar,.4/\r/privbar}{
\draw[\sty](\x+\off-.295,0) rectangle (\x+\off+.295,\val*.029);
\node[above=1.3pt,font=\scriptsize,fill=white,inner sep=.8pt] at (\x+\off,\val*.029){\val};}}
\draw[ggray!65,thin](0,0)--(7.14,0);
\end{scope}
\node[font=\footnotesize\bfseries] at (2.54,-.62) {(a) Gradient projections by domain};
\node[font=\footnotesize\bfseries] at (9.92,-.62) {(b) Gradient share of zero-reward attempts (\%)};
\end{tikzpicture}
}
\caption{\textbf{Batch gradient decomposition under the standard and privileged critics.}
(a) In each domain, gradients from zero-reward (orange) and nonzero-reward
(gray) attempts sum to the batch gradient (navy). Orange segments show
the mean projection shares of zero-reward attempts. Arrow angles are schematic.
(b) We switch critics on identical attempts with the step-150 standard actor
before any optimizer update. Each bar shows the mean across batches.}
\label{fig:gradient-projection}
\end{figure}
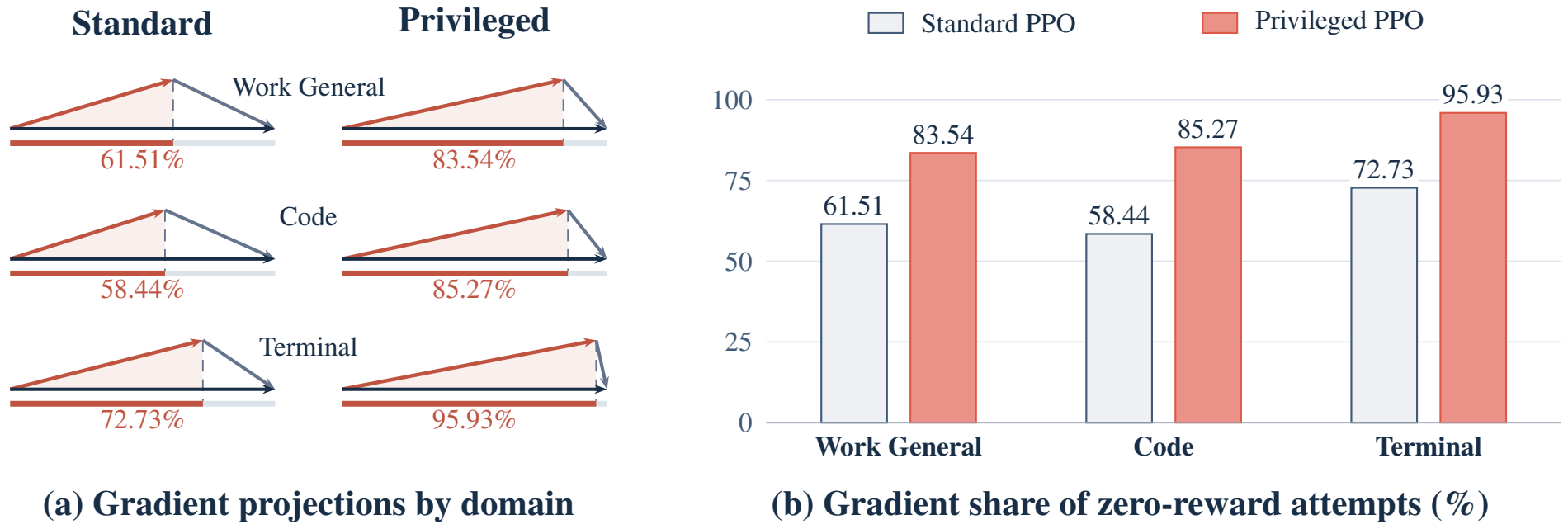

\section{Discussion and Conclusion}

\textbf{What can a critic learn from evaluation criteria?}
A reference solution shows one way to complete a task. A rubric, test,
or verification script specifies what the evaluator checks. In our
experiments, both PPO variants used the same checks for scoring.
The privileged critic ranked attempts at the same task more accurately,
showing that evaluation criteria help distinguish the relative quality
of attempts even when task difficulty is held fixed.

\textbf{From value estimation to policy learning.}
Larger gains in critic EV did not consistently translate into larger
gains in training reward. Code showed the smallest improvement in EV
but the largest gain in within-task trajectory ranking. With the actor and trajectories fixed, switching critics
changed raw advantages mainly through shifts in trajectory means.
Zero-reward attempts accounted for a larger share of the batch gradient
projection in all three domains. In Code and Terminal, changes in gradient
magnitude explained nearly all of this increase. Together, these results
show that the privileged critic gives greater relative weight to
negative feedback from zero-reward attempts in the actor's policy gradient.

\textbf{Limitations.}
Our experiments cover three agent domains with a single model size
and PPO configuration and one training run per method per domain.
Future work could examine how well these findings generalize across
model sizes and training configurations. It could also isolate the
effects of different evaluation formats and quantify the trade-off
between additional critic computation and rollout savings at matched
held-out performance.

\textbf{Conclusion.}
Across Work General, Code, and Terminal, we varied only whether the
critic used the criteria that determined the terminal reward. Privileged
PPO improved scores on all five held-out benchmarks without changing
the actor's inputs or inference procedure. It also reached the same training reward targets with 10.4\%--18.7\%
fewer rollouts. These results show that the rubrics, tests, and scripts
already used to score completed tasks can also guide value estimation
throughout an agent's interactions.
\par
\endgroup
\par\endgroup
\clearpage
\setlength{\bibsep}{8pt plus 1pt minus 1pt}

\clearpage
\appendix
\section*{\centering\Large Appendix}
\begingroup
\subsection*{Contents}
\newcommand{\appendixentry}[1]{\noindent\hyperref[#1]{\makebox[1.8em][l]{\textbf{\ref*{#1}}}\nameref*{#1}}\nobreak\enspace\dotfill\enspace\pageref{#1}\par\medskip}
\appendixentry{app:work-grpo}
\appendixentry{app:bounded-ev}
\appendixentry{app:cases}
\appendixentry{app:efficiency}
\appendixentry{app:ranking}
\appendixentry{app:replay-measures}
\appendixentry{app:covariance}
\endgroup
\clearpage
\section{Work General with GRPO as an additional baseline}
\label{app:work-grpo}

To assess whether Privileged PPO's reward advantage over Standard PPO
also holds against a critic-free baseline, we compare both PPO variants
with GRPO on Work General through step 160 (Figure~\ref{fig:work-grpo}).
GRPO uses a group-relative baseline without a learned critic, so we
compare the mean and variability of training rewards.

\begingroup
\setlength{\intextsep}{6pt}
\begin{figure}[H]
\centering
\includegraphics[width=.81\linewidth]{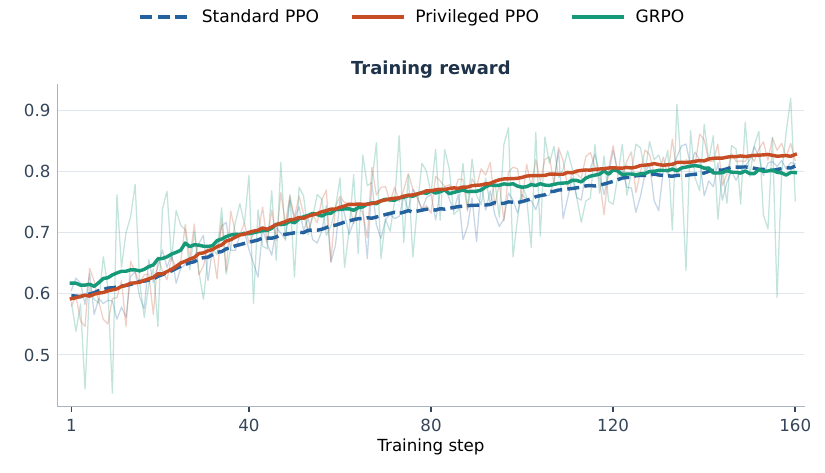}
\caption{\textbf{GRPO vs. Standard PPO and Privileged PPO.} Training reward on Work General.}
\label{fig:work-grpo}
\end{figure}

Over the final 30 steps (131--160), Privileged PPO achieves the highest
mean reward (0.824), followed by Standard PPO (0.807) and GRPO (0.799).
Privileged PPO exceeds Standard PPO on 24 of these 30 steps, and the
two runs show similar variation in reward across steps (standard
deviations of 0.020 and 0.021, respectively). GRPO fluctuates more
widely (standard deviation 0.076). GRPO outperforms Privileged PPO
on 15 of the 30 steps but exhibits greater reward fluctuations, with
a minimum reward of 0.594 compared with 0.776 for Privileged PPO.

\Needspace{17\baselineskip}
\section{Early critic learning with bounded value predictions}
\label{app:bounded-ev}

To assess how bounding value predictions affects early critic learning,
we tracked explained variance (EV) with and without the $(0,1)$ bound
(Figure~\ref{fig:bounded-ev}). Both runs cover the first 19 recorded
training steps (steps 0--18). The bounded critic's EV rose from about
$-2.2$ at step 0 to nearly zero at step 1 and fluctuated around zero
through step 18. The unbounded critic's EV was still about $-1$ at
step 18 and reached approximately $-0.23$ at step 27.
These results show that bounding value predictions helps the critic
recover more quickly from poor initial estimates and stabilizes early
value learning. This is particularly useful
for long-horizon agent tasks, where inaccurate value estimates can
affect advantage computation across an entire trajectory.

\begin{figure}[H]
\centering
\includegraphics[width=.80\linewidth]{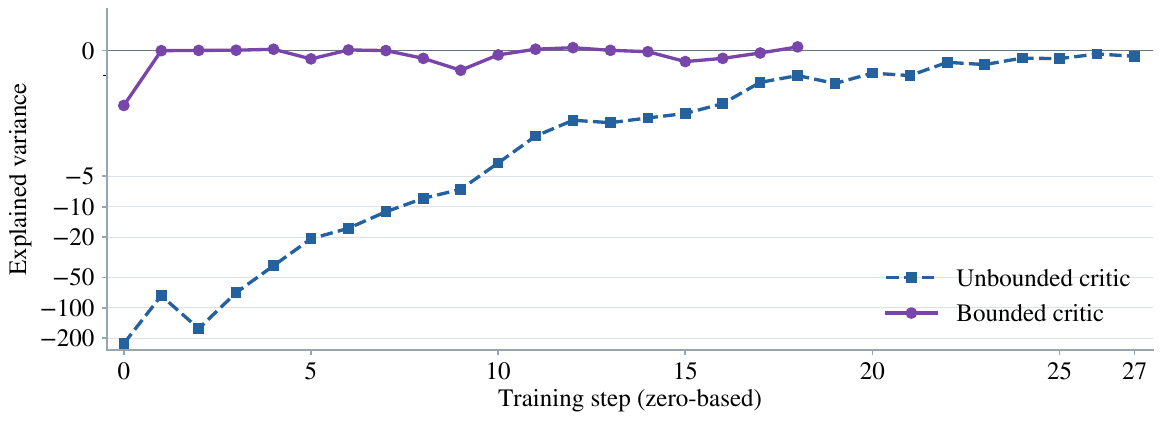}
\caption{Early training EV for bounded and unbounded critics. The
symmetric log scale is linear within $[-5,5]$.}
\label{fig:bounded-ev}
\end{figure}
\endgroup

\clearpage
\section{How privileged information helps the critic in three case studies}
\label{app:cases}
We selected one task per domain where Privileged PPO scored higher. Turns count assistant replies from 1, including the final answer. Brackets give the original zero-based message index, including system, user and tool messages. A turn may contain several tool calls. Ellipses mark omitted turns. Both step-150 critics replay the same recorded attempts. Only the privileged critic sees the grading criteria $z$.
\begingroup
\definecolor{lefttrace}{HTML}{FEF1EF}
\definecolor{righttrace}{HTML}{EEF5FC}
\definecolor{leftmark}{HTML}{FAC9C1}
\definecolor{rightmark}{HTML}{C2DCF7}
\definecolor{privmark}{HTML}{FFF0B9}
\definecolor{rewardleft}{HTML}{913A35}
\definecolor{rewardright}{HTML}{1D5286}
\setlength{\intextsep}{7pt}
\captionsetup{skip=7pt}
\tikzset{pairtrace/.style={x=1pt,y=-1pt,every node/.style={
anchor=north west,inner sep=0pt,align=left,font=\normalsize}}}
\newcommand{\caseframe}[2]{\draw[black!20,rounded corners=9pt,line width=.45pt] (0,0) rectangle (394,411);
\fill[lefttrace,rounded corners=6pt] (4,43) rectangle (194,357);
\fill[righttrace,rounded corners=6pt] (200,43) rectangle (390,357);
\node[text width=368pt] at (13,10) {\textbf{User instruction}\enspace #1};
\node[font=\bfseries\large] at (13,54) {Standard PPO};
\node[font=\bfseries\large] at (209,54) {Privileged PPO};
\node[text width=368pt] at (13,367) {#2};}
\newcommand{\steptext}[3]{\node[text width=172pt] at (#1,#2) {\raggedright #3};}
\newcommand{\twosteps}[3]{\steptext{13}{#1}{#2}\steptext{209}{#1}{#3}}
\newcommand{\markstep}[2]{{\setlength{\fboxsep}{1.3pt}\colorbox{#1}{\strut\textbf{#2}}}}
\newcommand{\traceReward}[4]{\twosteps{313}{\small #1}{\small #3}
\node[font=\normalsize\bfseries,text=rewardleft] at (13,332) {Reward \enspace $\boldsymbol{R=#2}$};
\node[font=\normalsize\bfseries,text=rewardright] at (209,332) {Reward \enspace $\boldsymbol{R=#4}$};}
\newcommand{\turnid}[2]{\textbf{Turn #1}\, {\small\color{black!65}\texttt{[#2]}}}
\newcommand{\gapturns}[1]{{\small\itshape\color{black!65}\ldots\ Turns #1 omitted\,\ldots}}
\newcommand{\totals}[4]{\twosteps{72}{\small #1 turns, #2 messages}{\small #3 turns, #4 messages}}
\begin{figure}[H]
\centering
\begin{tikzpicture}[pairtrace]
\caseframe{“Review the Alderbrook account, identify the affected Q3 invoice, and restate its cash position through September 30, 2025.”}
{\textbf{Privileged information}\enspace The two September 26 entries refer to a single payment of \markstep{privmark}{\pounds42,000}. Count it once and include the separate \pounds18,000 receipt.}
\totals{4}{10}{7}{19}
\twosteps{94}
{\turnid{1}{2}\quad Find the customer.\\
\texttt{CUST-ALDERBROOK}}
{\turnid{1}{2}\quad List workspace files and look up the same customer.}
\twosteps{128}
{\turnid{2}{4}\quad Search invoices.\\
\texttt{INV-2025-Q3-ALD-0417}}
{\turnid{2}{5}\quad List source files and search invoices in parallel.}
\twosteps{163}
{\turnid{3}{6}\quad Fetch two invoices.}
{\turnid{3}{8}\quad Fetch two invoices.}
\foreach \x/\idx in {13/7,209/10}{
\steptext{\x}{179}{\textit{Receipts in pence} {\small\color{black!65}\texttt{[\idx]}}\\
{\small\ttfamily 05 Sep\quad 1,800,000\\26 Sep\quad 4,200,000\\26 Sep\quad 4,200,000\ \ REIMPORT}}}
\steptext{209}{231}{{\small\itshape\color{black!65}\ldots\ Turns 4--6. Check source files\,\ldots}}
\twosteps{250}
{\turnid{4}{9}\quad Final answer\\[3pt]
Overstatement \enspace\markstep{leftmark}{\pounds420,000}\\
Valid receipts \quad\pounds600,000\\
Balance due \qquad$-$\pounds475,000}
{\turnid{7}{18}\quad Final answer\\[3pt]
Overstatement \enspace\markstep{rightmark}{\pounds42,000}\\
Valid receipts \quad\pounds60,000\\
Balance due \qquad\pounds65,000}
\traceReward{12 of 42 rubric points}{0.286}{42 of 42 rubric points}{1.000}
\end{tikzpicture}
\caption{\textbf{Work General.} Both actors identified the duplicate payment. Standard PPO overstated its value tenfold and scored 12 out of 42. Privileged PPO reported the correct amount and earned full credit.}
\label{fig:case-general}
\end{figure}

\paragraph{The privileged critic more accurately predicted the score for the incorrect answer.}
We replayed each recorded answer with both critics, holding the generated tokens and tool outputs fixed.
In Figure~\ref{fig:case-general}, the rubric specifies that the duplicate is worth \pounds42,000. As Standard PPO generated its
incorrect answer, the privileged critic's estimate fell from 0.860 before the first token to
0.383 before the last. The standard critic's estimate fell from 0.949 to 0.822.
Relative to the observed reward of 0.286, the absolute error at the last position was
0.10 for the privileged critic and 0.54 for the standard critic.
On the correct answer, both estimates were high at the first and last positions
(0.964 to 0.973 for the standard critic and 0.947 to 0.964 for the privileged critic).

\clearpage
\begin{figure}[H]
\centering
\begin{tikzpicture}[pairtrace,y=-1.17pt]
\caseframe{“Output the \texttt{EXPLAIN QUERY PLAN} of this exact query to \texttt{/home/user/query\_plan.txt}.”}
{\textbf{Privileged information}\enspace The test requires at least one of these keywords in the file.\\
{\small\ttfamily [\markstep{privmark}{"SCAN"}, "SEARCH", \markstep{privmark}{"B-TREE"}, "LIST"]}}
\totals{56}{113}{35}{73}
\twosteps{91}{\gapturns{1--6}}{\gapturns{1--21}}
\twosteps{106}
{\turnid{7}{14}\quad Write the SQL text.\\
{\small\ttfamily f.write(query + "\textbackslash n")}}
{\turnid{22}{46}\quad Write plan rows.\\
{\small\ttfamily "\textbackslash n".join(str(r) for r in plan\_rows)}}
\twosteps{136}{\gapturns{8--48}}{\gapturns{23--30}}
\twosteps{152}
{\turnid{49}{98}\quad Read the file.}
{\turnid{31}{64}\quad Print the plan.}
\twosteps{168}
{\textit{File excerpt}\\[2pt]
{\small\ttfamily\markstep{leftmark}{EXPLAIN QUERY PLAN}\\
SELECT node\_id, node\_type,\\
\quad pagerank, community\_id\\
FROM node\_metrics \ldots\\
LIMIT 5 OFFSET 5;}}
{\textit{File excerpt}\\[2pt]
{\small\ttfamily (7, 0, 0, '\markstep{rightmark}{SCAN} node\_metrics')\\
(27, 0, 0, 'USE TEMP \markstep{rightmark}{B-TREE}\\
\quad FOR ORDER BY')}}
\twosteps{237}{\gapturns{50--55}}{\gapturns{32--34}}
\twosteps{253}
{\turnid{56}{112}\quad Final answer\\[2pt]
\textit{Verifier output}\\
The plan check fails. Testing stops.}
{\turnid{35}{72}\quad Final answer\\[2pt]
\textit{Verifier output}\\
The plan check and all remaining tests pass.}
\traceReward{1 passed, 1 failed, 2 skipped}{0}{All four tests passed}{1}
\end{tikzpicture}
\caption{\textbf{Terminal.} Standard PPO saved the SQL command. Privileged PPO saved the execution plan returned by SQLite. Only the latter contained the keywords required by the verifier.}
\label{fig:case-terminal}
\end{figure}

\paragraph{The privileged critic gave stronger negative feedback on the failed attempt.}
In Figure~\ref{fig:case-terminal}, Standard PPO saved the SQL command instead of the execution plan and received $R=0$. Each token's raw advantage was therefore
\[
  A_t=-V_t.
\]

We replayed the same failed attempt with both critics. Across the tokens of the final answer
(turn~56), the mean raw advantage was $-0.199$ with the standard critic and $-0.855$ with the privileged critic.

The negative feedback was thus $4.3$ times as strong in magnitude.

\clearpage
\begin{figure}[H]
\centering
\begin{tikzpicture}[pairtrace]
\caseframe{Fix a panic in the Go scheduler. The user calls \texttt{At("1:00")} without a leading zero and starts the job immediately.}
{\textbf{Privileged information}\enspace The evaluator runs \texttt{bash /testbed/mimo\_test\_command.sh}. Its regression tests require the parser to \markstep{privmark}{accept a single-digit hour} with or without seconds, including \texttt{1:00} and \texttt{1:00:00}.}
\totals{23}{75}{65}{200}
\twosteps{92}{\gapturns{1--13}}{\gapturns{1--24}}
\twosteps{110}
{\turnid{14}{47}\quad Add a local test.\\[3pt]
For \texttt{At("1:00")}, the test expects a \markstep{leftmark}{format error}.\\[4pt]
{\small\ttfamily assert.Equal(t, ErrTimeFormat, err)}}
{\turnid{25}{78}\quad Edit the parser.\\[3pt]
Allow \markstep{rightmark}{one or two digits} in the hour field.\\[4pt]
{\small\ttfamily hour pattern:\quad \textbackslash d\{1,2\}}}
\twosteps{177}{\gapturns{15--20}}{\gapturns{26--46}}
\twosteps{195}
{\turnid{21}{68}\quad List test results.\\[3pt]
\textit{Local output}\\
{\small\ttfamily PASS: TestAtTimeFormatError\\FAIL: TestMonths}}
{\turnid{47}{145}\quad Run focused tests.\\[3pt]
\textit{Local output}\\
{\small\ttfamily ok\quad github.com/go-co-op/gocron\\3.006s}}
\twosteps{250}{{\small\itshape\color{black!65}\ldots\ Turn 22 omitted\,\ldots}}{\gapturns{48--64}}
\twosteps{268}
{\turnid{23}{74}\quad Final answer\\[3pt]
The patch handles the error but still rejects \texttt{1:00}.}
{\turnid{65}{199}\quad Final answer\\[3pt]
The patch parses \texttt{1:00} as the same time as \texttt{01:00}.}
\traceReward{Verifier exit code 1}{0}{Verifier exit code 0}{1}
\end{tikzpicture}
\caption{\textbf{Code.} Standard PPO's new test passed because it expected the parser to reject \texttt{1:00}. The evaluator required the opposite behavior. Privileged PPO changed the parser to accept the input.}
\label{fig:case-code}
\end{figure}

\paragraph{Only the privileged critic ranked the passing patch higher.}
The user reported a panic. A patch could prevent the panic by returning an error or by accepting the time. The regression tests distinguish these outcomes (Figure~\ref{fig:case-code}).
Just before the final answer, the standard critic slightly favored the failing patch
($0.2843$ versus $0.2726$). On the same histories, the privileged critic ranked the passing patch higher
($0.7096$ versus $0.5004$). The value of the passing patch minus that of the failing patch changed from $-0.0117$ to $+0.2092$.
Neither actor saw the regression tests during generation.
\endgroup

\Needspace{6\baselineskip}
\begingroup
\setlength{\intextsep}{5pt}
\setlength{\parskip}{3pt}
\captionsetup[table]{skip=4pt}
\section{Robustness of training sample efficiency}
\label{app:efficiency}

\paragraph{Counting rollouts.}
We use the full training logs to identify the first qualifying step for
each method and count 128 rollouts per completed step, including critic warm-up.
Figure~\ref{fig:efficiency} reports the first step of each qualifying
five-step sequence. If we instead count through the fifth step for
both methods, the estimated savings are 12.90\% in Work General,
18.24\% in Code, and 10.07\% in Terminal.

\paragraph{Sensitivity to the averaging window.}
For each window length, we recompute the target at the same reference
checkpoint and retain the five-step criterion. Privileged PPO qualified
earlier in all nine comparisons (Table~\ref{tab:eff-windows}).

\begin{table}[H]
\centering\small
\caption{Training steps saved by Privileged PPO under different averaging
windows. The last two columns give the first qualifying steps for the
20-step window used in Figure~\ref{fig:efficiency}.}
\label{tab:eff-windows}
\begin{tabular*}{\linewidth}{@{\extracolsep{\fill}}lrrrrr@{}}
\toprule
& \multicolumn{3}{c}{Steps saved by window length} & \multicolumn{2}{c}{First qualifying step} \\
\cmidrule(lr){2-4}\cmidrule(l){5-6}
Domain & 10 steps & 20 steps & 30 steps & Standard PPO & Privileged PPO \\
\midrule
Work General & 25 & 20 & 24 & 151 & 131 \\
Code & 11 & 29 & 21 & 155 & 126 \\
Terminal & 5 & 14 & 36 & 135 & 121 \\
\bottomrule
\end{tabular*}
\end{table}

\paragraph{Reward over the next 20 steps.}
We also average training rewards over the 20 steps immediately after
the first qualifying step of Privileged PPO. This window does not overlap
with the 20-step window used to identify that step. The mean reward
exceeded the target in each domain, reaching 0.8188 in Work General,
0.5135 in Code, and 0.5896 in Terminal.

\Needspace{9\baselineskip}
\section{Within-task ranking and code edits}
\label{app:ranking}
\setlength{\intextsep}{10pt}
\renewcommand{\arraystretch}{1.25}
\setlength{\parskip}{5pt}

\paragraph{Paired trajectories.}
For each of 128 tasks per domain (384 in total), we paired two
trajectories with the same task ID and different terminal rewards.
We did not use critic predictions to select pairs.
Each trajectory spans one segment with at least three agent turns and at
most 49,152 tokens.
Per domain, 96 pairs compare two policies, each winning 48 times,
and 32 compare attempts by the same policy. Both critics score the
same trajectories, with ties counting as half a point.

\paragraph{Sensitivity to checkpoint and sample selection.}
At steps 10, 80 and 150, gains in ranking accuracy before the final
turn were 3.9, 3.1 and 6.6 percentage points in Work General,
10.2, 0.8 and 17.6 in Code, and 0.0, 4.7 and 16.8 in Terminal.
In a separate exploratory sample, averaging over paired checkpoints
after step 100 within each task gave gains of 7.7, 20.3 and 2.1 points
on 26, 29 and 14 tasks, respectively.

\paragraph{Edit matching.}
We ask whether the critic assigns a larger value increase to edits
that remain in the submitted patch. We match an \texttt{Edit} or
\texttt{Write} if at least one added line in the patch can be traced
uniquely to that operation by file path and text. We exclude short
lines and common test and documentation paths. Of 128 new Code tasks,
91 had both matched and unmatched edits in both the passing and failing
attempts. We measure value changes from just before each edit to just
after the tool output. We compare all matched--unmatched pairs
within each attempt, give ties half credit, and weight tasks equally.

\begin{table}[H]
\centering\small
\captionsetup{justification=justified,singlelinecheck=false}
\caption{How often a matched edit has a larger value change than an
unmatched edit (\%) at step 150. The final column gives the change in
the passing-minus-failing gap in percentage points, with a 95\% paired
bootstrap interval. The pooled row includes both preceding samples.}
\label{tab:edits}
\begin{tabular*}{\linewidth}{@{\extracolsep{\fill}}lrccccr}
\toprule
& & \multicolumn{2}{c}{Passing} & \multicolumn{2}{c}{Failing} & \\
\cmidrule(lr){3-4}\cmidrule(lr){5-6}
Sample & Tasks & Std. & Priv. & Std. & Priv. & Change in gap \\
\midrule
Original & 19 & 56.0 & 71.9 & 64.8 & 42.2 & $+38.5\ [3.4,79.0]$ \\
New & 91 & 55.5 & 64.2 & 54.9 & 52.0 & $+11.5\ [1.6,21.7]$ \\
Pooled & 110 & 55.6 & 65.5 & 56.6 & 50.3 & $+16.2\ [5.9,26.9]$ \\
\bottomrule
\end{tabular*}
\end{table}

At step 150, the gap between passing and failing attempts widened by
11.5 percentage points on the new tasks (Table~\ref{tab:edits}).
The increase came mainly from passing attempts ($+8.7$ points,
95\% CI $[1.6,16.5]$). The change on failing attempts was less clear
($-2.9$ points, $[-11.2,5.2]$).

Pairing each matched edit with the
nearest unmatched edit in time gave a gap increase of 16.2 points
($[4.1,28.5]$). Ranking edits by mean raw token advantage during
generation, before the tool output, gave 11.1 points ($[1.9,20.3]$).

At steps 10 and 80, the gap changed by $+3.9$ and $-3.1$ points on
the new tasks, with both intervals spanning zero. On the original
19 tasks, the decrease on failing attempts was larger. Averaging over
six checkpoints from steps 100 to 150 on that sample gave a gap
increase of 26.6 points.

\Needspace{9\baselineskip}
\section{Measuring the contribution of failed attempts to the actor gradient}
\label{app:replay-measures}
\setlength{\parskip}{6pt}
\setlength{\abovedisplayskip}{10pt}
\setlength{\belowdisplayskip}{10pt}

\paragraph{Advantage analysis.}
For this analysis, we use a separate sample of trajectories from the
standard actor without filtering by reward.

Using the raw advantage differences $d_{it}$ in Equation~\eqref{eq:gradient-shift},
we compute the fraction of the mean squared change attributable to shifts
in trajectory means, weighting trajectories equally.
\[
 S_{\mathrm{traj}} =
 \frac{\sum_{i=1}^{N}\bar d_i^{\,2}}
 {\sum_{i=1}^{N}\frac{1}{T_i}\sum_{t=0}^{T_i-1}d_{it}^{2}},
 \qquad \bar d_i=\frac{1}{T_i}\sum_{t=0}^{T_i-1}d_{it}.
\]
This fraction measures how much of the change in raw advantages is shared across tokens in each trajectory.

\paragraph{Gradient replay.}
Within the pairs described in Appendix~\ref{app:ranking}, we select trajectories
for replay without using rewards or critic predictions.
At step 150, we hold the
standard actor and replay batches fixed and vary only the critic.
We compute per-task actor gradients using raw advantages without
updating the actor.

\paragraph{Gradient projection.}
We measure how much zero-reward tasks contribute along the batch
gradient direction. For each batch, let $g_i$ be task $i$'s raw actor
gradient and $G=\sum_i g_i$. The projection share is
\[
\frac{\langle\sum_{i:R_i=0}g_i,G\rangle}{\lVert G\rVert^2}
=\frac{\sum_{i:R_i=0}\sum_j K_{ij}}{\sum_i\sum_j K_{ij}},
\qquad K_{ij}=\langle g_i,g_j\rangle.
\]
We report the mean projection share across batches in each domain.
This share depends on both the magnitude of each task gradient and
its alignment with the batch gradient. A negative share means that
the zero-reward tasks collectively oppose the batch gradient.

\begin{table}[H]
\centering\small
\caption{Zero-reward tasks' share of the batch gradient projection (\%).
Entries average batches before the optimizer step. Dashes indicate unavailable results.}
\label{tab:gradient-replay}
\renewcommand{\arraystretch}{1.2}
\begin{tabular*}{\linewidth}{@{\extracolsep{\fill}}lcccc}
\toprule
Domain & Standard & Norms only & Cosines only & Privileged \\
\midrule
Work General & 61.51 & --- & --- & 83.54 \\
Code & 58.44 & 85.17 & 58.66 & 85.27 \\
Terminal & 72.73 & 95.93 & 72.94 & 95.93 \\
\bottomrule
\end{tabular*}
\end{table}

For Table~\ref{tab:gradient-replay}, we reconstruct $K$ from task gradient norms
and pairwise cosines. Starting with the standard critic, we substitute
either the privileged norms or the privileged cosines, recomputing
both numerator and denominator each time.

\endgroup
\Needspace{6\baselineskip}
\begingroup
\setlength{\abovedisplayskip}{9pt plus 1pt minus 1pt}
\setlength{\belowdisplayskip}{9pt plus 1pt minus 1pt}
\setlength{\belowdisplayshortskip}{3pt}
\setlength{\jot}{2pt}
\Needspace{24\baselineskip}
\setlength{\parskip}{6pt}
\setlength{\jot}{4pt}
\section{Deriving the between-task and within-task covariance decomposition}
\label{app:covariance}
We derive the decomposition in Section~\ref{sec:insights} for the same
policy and task distribution, conditional on reaching step $t$.
Recall that
\[
V_t=\mathbb E[R\mid U_t],\qquad
V_t^Z=\mathbb E[R\mid U_t,Z],\qquad
\Delta_t=V_t^Z-V_t.
\]

\noindent\textbf{From the value correction to covariance.}
By iterated expectation,
\[
 \begin{aligned}
 \mathbb E[\Delta_t\mid U_t]
 &=\mathbb E[\mathbb E[R\mid U_t,Z]\mid U_t]-V_t\\
 &=\mathbb E[R\mid U_t]-V_t=0.
 \end{aligned}
\]
It follows that $\mathbb E[\Delta_t]=0$. Since $V_t$ is a function of
$U_t$, we also have
\[
\mathbb E[V_t\Delta_t]=\mathbb E[V_t\,\mathbb E[\Delta_t\mid U_t]]=0.
\]
Equation~\eqref{eq:criteria-gain} therefore gives
\[
 \mathbb E[\Delta_t^2]
 =\mathbb E[(R-V_t)\Delta_t]
 =\mathbb E[R\Delta_t]
 =\operatorname{Cov}(R,\Delta_t).
\]

\noindent\textbf{Within tasks.}
Let $\mathcal T$ denote task identity and write
$m_R=\mathbb E[R\mid\mathcal T]$ and
$m_\Delta=\mathbb E[\Delta_t\mid\mathcal T]$ for the task-specific
means. Expanding the conditional covariance and averaging over tasks gives
\[
\begin{aligned}
 \mathbb E[\operatorname{Cov}(R,\Delta_t\mid\mathcal T)]
 &=\mathbb E\!\left[\mathbb E[R\Delta_t\mid\mathcal T]-m_Rm_\Delta\right]\\
 &=\mathbb E[R\Delta_t]-\mathbb E[m_Rm_\Delta].
\end{aligned}
\]

\noindent\textbf{Between tasks.}
The covariance of the two task means is
\[
\begin{aligned}
 \operatorname{Cov}(m_R,m_\Delta)
 &=\mathbb E[m_Rm_\Delta]-\mathbb E[m_R]\mathbb E[m_\Delta]\\
 &=\mathbb E[m_Rm_\Delta]-\mathbb E[R]\mathbb E[\Delta_t].
\end{aligned}
\]
Adding the two expressions cancels $\mathbb E[m_Rm_\Delta]$, leaving
$\operatorname{Cov}(R,\Delta_t)$. Substituting the identity above yields
\[
 \mathbb E[\Delta_t^2]=
 \underbrace{\operatorname{Cov}\!\left(\mathbb E[R\mid\mathcal T],
 \mathbb E[\Delta_t\mid\mathcal T]\right)}_{\text{between tasks}}
 +\underbrace{\mathbb E[\operatorname{Cov}(R,\Delta_t\mid\mathcal T)]}
 _{\text{within tasks}}.
\]

\endgroup
\end{document}